\documentclass[letterpaper,journal]{IEEEtran}

\usepackage{amsmath,amsfonts,amssymb}
\usepackage{algorithmic}
\usepackage{algorithm}
\usepackage{array}
\usepackage{booktabs}
\usepackage[caption=false,font=normalsize,labelfont=sf,textfont=sf]{subfig}
\usepackage{textcomp}
\usepackage{url}
\usepackage{graphicx}
\usepackage{cite}
\usepackage{orcidlink}
\hypersetup{hidelinks,unicode=true}

\newcommand{\method}{ML-2DGS}
\newcommand{\methodext}{ML-2DGS-Ext}

\begin{document}

\title{ML-2DGS: Real-Time 2D Gaussian Image Fitting for Individual Targets via Learned Gradient Dynamics}

\author{\v{S}imon~Tibensk\'y\,\orcidlink{0009-0002-2417-2811},
        Marek~Van\v{c}o\,\orcidlink{0000-0003-3929-0183},
        Gregor~Rozinaj\,\orcidlink{0000-0001-7554-4748},
        and~Radoslav~Vargic\,\orcidlink{0000-0002-0617-5237}%
\thanks{This work has been submitted to the IEEE for possible publication. Copyright may be transferred without notice, after which this version may no longer be accessible.}%
\thanks{All authors are with the Institute of Multimedia Information and Communication Technologies, Faculty of Electrical Engineering and Information Technology, Slovak University of Technology in Bratislava, 812~19 Bratislava, Slovakia (e-mail: simon.tibensky@stuba.sk; radoslav.vargic@stuba.sk).}%
\thanks{Corresponding author: \v{S}imon Tibensk\'y (e-mail: simon.tibensky@stuba.sk).}%
\thanks{This work was funded by the Faculty of Electrical Engineering and Information Technology of the Slovak University of Technology in Bratislava, Slovakia, under Contract No. FEI-VZ-PIT-2025-05; by the project Digital Technologies for Secure Immersive Communications (DISIC), No. 09I05-03-V02-00077; and by the project Research, Development, Testing, and Validation of AI-Driven 5G/6G Integration with Edge Computing for Ultra-Low-Latency, Reliable, and Secure Communication Systems with Potential Applications in Industry, Transportation, and Healthcare, No. 401101C689.}%
}

\markboth{IEEE Transactions on Image Processing}%
{Tibensk\'y \MakeLowercase{\textit{et al.}}: Real-Time 2D Gaussian Image Fitting for Individual Targets}

\maketitle

\begin{abstract}
\boldmath
Two-dimensional Gaussian splatting provides an explicit image representation that renders efficiently, but fitting a previously unseen image still requires costly optimization for that target. We present ML-2DGS, a learned optimizer that retains feedback from differentiable rendering while replacing long generic optimization trajectories with a short sequence of rollouts conditioned on gradients. Starting from deterministic content-aware initialization, each rollout renders the current Gaussian state, differentiates its reconstruction loss, and applies a shared transition to the position, anisotropic scale, rotation, and color of every primitive. A compact model with two rollouts initializes, fits, and renders 30k Gaussians at $512\times512$ in 13.94~ms (71.72~FPS); the same checkpoint processes 105k Gaussians at $1280\times720$ in 22.55~ms (44.34~FPS). Under matched initialization, rendering, gradient computation, state constraints, and budget, the learned transition improves PSNR over AdamW by 1.23~dB after two gradient evaluations and by 2.76~dB after eight. A separately trained variable horizon model extends the quality versus latency range and reaches 42.93~dB in 0.895~s under a fixed cap of 50 rollouts with incumbent selection based on the objective. These results demonstrate real-time construction, rather than only real-time rendering, of Gaussian image representations for individual targets.
\unboldmath
\end{abstract}


\section{Introduction}
\label{sec:introduction}
\IEEEPARstart{T}{wo-dimensional} Gaussian splatting represents an image as a finite set of anisotropic primitives with explicit position, covariance, and color. Once fitted, such representations can be rendered efficiently and manipulated directly at the primitive level \cite{zhang2024gaussianimage,zhang2025imagegs}. The principal obstacle to interactive use is therefore no longer rendering an existing Gaussian image, but constructing a new Gaussian state for the target.

Conventional Gaussian image methods obtain high reconstruction quality through thousands of iterations that render, differentiate, and update. Their final representation may render at very high frame rates, while fitting each image still requires seconds or minutes. A system that receives a live camera frame, a newly generated image, or an intermediate result in a downstream vision pipeline cannot use the representation until fitting has completed. We consequently study \emph{fitting at frame scale}: constructing a complete, renderable 2D Gaussian representation of an unseen image within the latency budget of a video frame.

Recent work reduces fitting cost through content-aware initialization, deep priors, structured Gaussian allocation, or direct parameter prediction \cite{zeng2025instant,tai2025eigengs,kim2026ellipssian,wang2026fast2dgs,zeng2026air,zhu2025lig,pan2026sgi}. These approaches amortize initialization, direct parameter prediction, or parts of the subsequent fitting process. Pure feed-forward predictors do not repeatedly correct their output from its current reconstruction error, whereas hybrid methods retain generic fine-tuning during inference. Classical optimizers receive this feedback but require many iterations. \method{} instead amortizes the \emph{optimization dynamics}. Each rollout renders the current Gaussian state, differentiates the reconstruction objective, and converts the resulting gradient over Gaussian parameters into a learned update specialized for each parameter group. The optimizer network is fixed during inference; the Gaussian set for each image remains explicit and continues to respond to measured reconstruction error.

We instantiate this principle in two operating regimes. The compact model is trained for a small, predetermined rollout horizon and is designed for real-time conversion of individual frames. The extended model supports multiple horizons while preserving linear primitive processing and adding local residual evidence, spatial communication aligned with the image, optimization progress signals, and global action control. It exposes several operating points that trade quality for latency over its useful rollout prefix without changing the representation or update mechanism. Gaussian cardinality is an explicit capacity and latency control, while the initializer allocates that capacity according to image content. A scale law that preserves density transfers the same checkpoint across pairs of resolution and cardinality, and a fused cached CUDA vector--Jacobian path reduces the cost of obtaining the update gradient.

\begin{figure*}[!t]
    \centering
    \includegraphics[width=\textwidth]{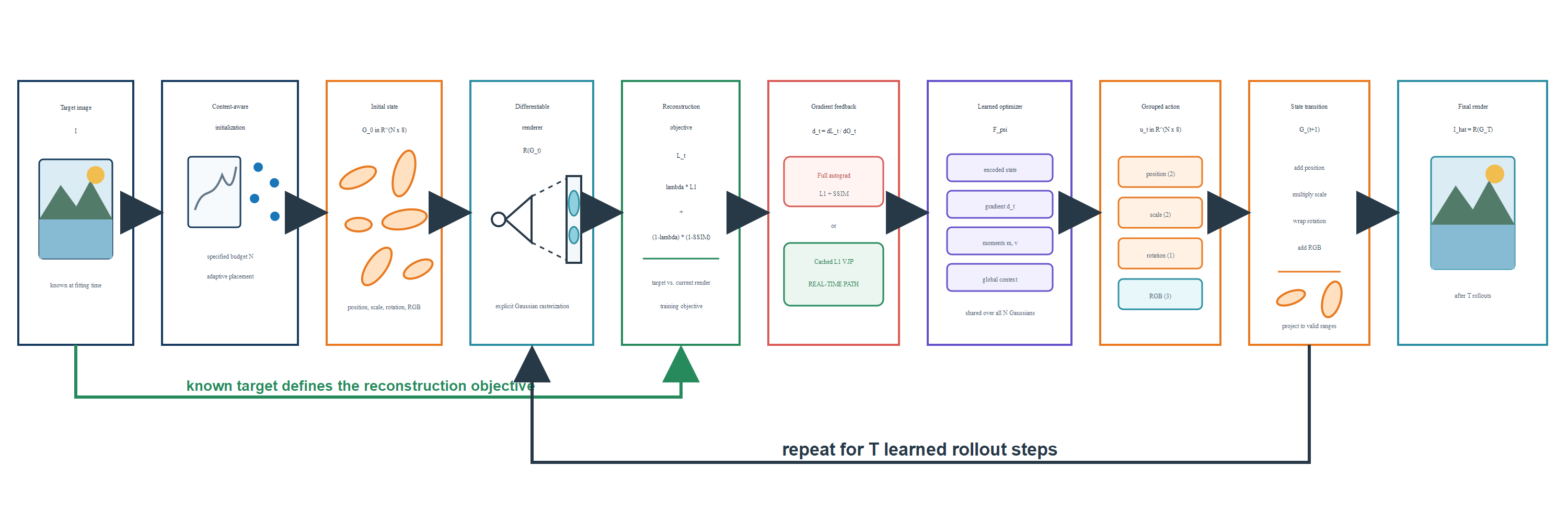}
    \caption{Overview of \method. A deterministic content-aware initializer allocates an externally specified Gaussian capacity across the target image. Each rollout renders the current state, evaluates its reconstruction error against the known target, obtains a gradient over Gaussian parameters, and applies a shared learned transition. Network weights remain frozen throughout inference; only the Gaussian parameters for the target are updated. A small fixed rollout count enables fitting at frame scale, whereas additional rollouts trade latency for reconstruction quality.}
    \label{fig:overview}
\end{figure*}

The central claim is not merely that an already fitted Gaussian image can be rendered in real time. It is that a Gaussian representation for a new target can itself be \emph{constructed} at frame scale. On an RTX~4090, two learned rollouts fit and render 30k Gaussians at $512\times512$ in 13.94~ms, while four rollouts remain below the interval of a 30-FPS stream. The same checkpoint trained for two rollouts fits 105k Gaussians at $1280\times720$ in 22.55~ms. With a larger rollout budget, the learned update principle reaches higher fidelity within a subsecond budget. To our knowledge, prior systems for fitting 2D Gaussian images have not reported complete construction for a new target within a 30-FPS frame interval while retaining feedback from differentiable rendering during inference. Figure~\ref{fig:overview} summarizes this conversion path.

Our contributions are threefold:
\begin{itemize}
    \item We introduce a learned transition conditioned on gradients for 2D Gaussian image fitting. It converts a small number of gradients from differentiable rendering into coordinated updates of position, anisotropic scale, rotation, and color while keeping the representation for each target explicit.
    \item We demonstrate fitting at frame scale with iterative gradient feedback: 30k Gaussians at $512\times512$ are initialized, updated twice, and rendered in 13.94~ms. A complementary model trained across several horizons supports higher fidelity within a subsecond budget by varying the number of rollouts.
    \item We isolate the learned update rule through a matched AdamW control and provide synchronized latency decomposition, paired uncertainty, evaluation at native resolution, transfer across resolutions, and comparisons with six recent Gaussian image methods.
\end{itemize}

\section{Related Work}
\label{sec:related}

\subsection{Gaussian Image Representations}
Gaussian splatting became widely used as an explicit differentiable representation for rendering radiance fields \cite{kerbl2023gaussians}. GaussianImage transferred the primitive to the representation of a single image and introduced an accumulated summation rasterizer \cite{zhang2024gaussianimage}; Image-GS subsequently improved allocation based on content, tiled rasterization, and progressive fitting \cite{zhang2025imagegs}. GaussianImage++ increases parameter efficiency through densification guided by distortion and filtering aware of context \cite{li2026gaussianimagepp}. LIG organizes coarse and residual primitives into levels for representing large images \cite{zhu2025lig}, whereas SGI combines neural Gaussians organized around seeds with entropy coding \cite{pan2026sgi}. These methods primarily redesign the representation, allocation strategy, or compression pipeline. Our work retains an explicit state compatible with Image-GS and focuses on the optimization dynamics required to construct that state under a strict latency budget.

\subsection{Accelerated Gaussian Fitting}
A growing body of work amortizes part or all of the Gaussian fitting performed for each image. EigenGS maps image eigenspace structure to Gaussian parameters for rapid initialization \cite{tai2025eigengs}. Instant GaussianImage predicts a coarse adaptive representation and then fine-tunes it for the image \cite{zeng2025instant}. EllipssianNet learns anisotropic sampling from image structure \cite{kim2026ellipssian}. Fast-2DGS combines a deep Gaussian prior with attribute regression and limited subsequent optimization \cite{wang2026fast2dgs}. AIR eliminates iterative optimization during inference through staged residual prediction and predict--optimize--distill training \cite{zeng2026air}. These approaches demonstrate that strong image priors can substantially reduce fitting time. In contrast, \method{} deliberately preserves an explicit optimization trajectory during inference: every rollout observes the error of the current reconstruction and learns how to transform its gradient into the next Gaussian state.

\subsection{Learning to Optimize}
Learned optimizers parameterize an update rule and train it over a distribution of optimization problems \cite{andrychowicz2016learning,wichrowska2017learned}. Adam instead uses manually designed statistics of the first and second moments to rescale gradients coordinatewise \cite{kingma2015adam}. Learned update rules have also been applied to 3D Gaussian scene reconstruction from multiple views. LeOp-GS employs a pointwise learned optimizer for sparse view 3DGS, whereas Learn2Splat targets stable 3DGS optimization over long horizons \cite{lei2025leopgs,pearl2026learn2splat}. Our setting is different: \method{} fits a 2D Gaussian representation of one image under a complete frame latency budget. It shares one transition model across primitives, conditions every update on the current render gradient and optimizer state, and measures the complete conversion from target to renderable representation. The model for a fixed horizon uses a lightweight shared multilayer perceptron; the extended model additionally uses sampled residual evidence, spatial context aligned with the image, optimization progress, and global control signals. Both preserve linear processing in the number of primitives and avoid quadratic attention among primitives.

\section{Method}
\label{sec:method}

\subsection{Gaussian State and Reconstruction Objective}
Let $\mathbf{I}\in[0,1]^{H\times W\times3}$ denote a target image and
\begin{equation}
\mathcal{G}^{(t)}=\{\mathbf{g}_i^{(t)}\}_{i=1}^{N}, \qquad
\mathbf{g}_i=(\boldsymbol{\mu}_i,\mathbf{s}_i,\theta_i,\mathbf{c}_i)
\label{eq:gaussian_state}
\end{equation}
the Gaussian state after rollout $t$. Here $\boldsymbol{\mu}_i=(x_i,y_i)$ is a normalized image coordinate, $\mathbf{s}_i=(s_{x,i},s_{y,i})$ is an anisotropic normalized scale, $\theta_i$ is a rotation within the image plane, and $\mathbf{c}_i=(r_i,g_i,b_i)$ is RGB color. Each primitive therefore contains eight optimized scalars. The Image-GS compatibility wrapper inserts a constant opacity before rasterization; opacity is not predicted because it is fixed by the selected renderer configuration.

The state stores normalized axes, whereas Image-GS rasterizes in pixel coordinates. With $\mathbf{s}^{\mathrm{pix}}_i=(Ws_{x,i},Hs_{y,i})$, the covariance in pixel coordinates is
\begin{equation}
\boldsymbol{\Sigma}^{\mathrm{pix}}_i=\mathbf{R}(\theta_i)
\operatorname{diag}((Ws_{x,i})^2,(Hs_{y,i})^2)\mathbf{R}(\theta_i)^{\mathsf T},
\label{eq:covariance}
\end{equation}
and a differentiable rasterizer $\mathcal{R}$ produces
$\widehat{\mathbf{I}}^{(t)}=\mathcal{R}(\mathcal{G}^{(t)};H,W)$.
We define the visual fitting objective as
\begin{equation}
\mathcal{L}_{\mathrm{vis}}^{(t)}=
\lambda_1\frac{\|\widehat{\mathbf{I}}^{(t)}-\mathbf{I}\|_1}{3HW}
+(1-\lambda_1)\left[1-\operatorname{SSIM}(\widehat{\mathbf{I}}^{(t)},\mathbf{I})\right],
\label{eq:visual_loss}
\end{equation}
where SSIM uses an $11\times11$ Gaussian window \cite{wang2004ssim}. The meta objective trains the optimizer to minimize losses reached after a short sequence of updates, rather than after the thousands of generic iterations conventionally used to fit individual images.

\subsection{Content-Aware Initialization}
\label{sec:initialization}
We apply Sobel filters independently to the RGB channels and define the structural score at pixel $p$ as
\begin{equation}
q_p=\sqrt{\sum_c\left[(D_xI_c)_p^2+(D_yI_c)_p^2\right]+\epsilon}.
\label{eq:structural_score}
\end{equation}
Guided probabilities are proportional to $(q_p/\max_{p'}q_{p'})^2$. A fraction $1-\rho$ of the $N$ centers is sampled without replacement from this distribution, while the remaining fraction $\rho$ is sampled independently from the uniform distribution. The mixture concentrates capacity near structures with high spatial frequency without abandoning smooth regions. Initial colors are bilinearly sampled from the target, rotations are set to zero, and both scale axes start from a shared value $a$ in pixels. Initialization is deterministic for a fixed image key and random seed. Unless stated otherwise, $\rho=0.3$.

The cardinality $N$ specified by the user defines a reproducible operating point for capacity and latency; it does not impose a uniform spatial allocation. Center placement, color, and all subsequent geometric updates remain adaptive to the target. This separation lets the same optimizer serve different compute budgets while keeping comparisons at matched cardinality controlled.

A checkpoint trained at one primitive density should receive a comparable initial footprint when resolution and budget change. Let $(W_0,H_0,N_0,a_0)$ denote a reference configuration. Preserving image area per Gaussian gives
\begin{equation}
a(W,H,N)=a_0\sqrt{\frac{WH}{W_0H_0}\frac{N_0}{N}}.
\label{eq:auto_scale}
\end{equation}
We use $(W_0,H_0,N_0,a_0)=(512,512,30000,1.25)$. Equation~\eqref{eq:auto_scale} has no learned parameters and is activated automatically when no explicit initialization scale is provided.

\subsection{Primitive Features Conditioned on Gradients}
Differentiating Eq.~\eqref{eq:visual_loss} through the rasterizer yields one signal with eight dimensions per primitive,
\begin{equation}
\mathbf{d}_i^{(t)}=\frac{\partial\mathcal{L}_{\mathrm{vis}}^{(t)}}
{\partial\mathbf{g}_i^{(t)}}.
\label{eq:render_gradient}
\end{equation}
We initialize $\mathbf m_i^{(0)}=\mathbf v_i^{(0)}=\mathbf 0$ and, after observing the rollout-$t$ gradient, update
\begin{align}
\mathbf{m}_i^{(t+1)}&=\beta_1\mathbf{m}_i^{(t)}+(1-\beta_1)\mathbf{d}_i^{(t)},\\
\mathbf{v}_i^{(t+1)}&=\beta_2\mathbf{v}_i^{(t)}+(1-\beta_2)(\mathbf{d}_i^{(t)})^2,
\label{eq:moments}
\end{align}
with $\beta_1=0.9$ and $\beta_2=0.99$ and no bias correction. The updated moments are then passed to the learned transition. The primitive state is encoded as
\begin{equation}
\mathbf{e}(\mathbf{g}_i)=
[x_i,y_i,\log s_{x,i},\log s_{y,i},\sin\theta_i,\cos\theta_i,r_i,g_i,b_i].
\label{eq:param_encoding}
\end{equation}

Gradient magnitudes differ substantially across images and parameter groups. For a tensor $\mathbf{z}$ defined over a set, we use the normalized signed log transform
\begin{equation}
\begin{aligned}
\phi(\mathbf{z}_i)
&=\operatorname{sign}(\widetilde{\mathbf{z}}_i)
  \log(1+|\widetilde{\mathbf{z}}_i|),\\
\widetilde{z}_{i,k}&=z_{i,k}/a_k(\mathbf z),\\
a_k(\mathbf z)&=\max\!\left(\epsilon,N^{-1}\sum_j|z_{j,k}|\right).
\end{aligned}
\label{eq:gradient_normalization}
\end{equation}
This transform operates by image and by component, adapts to the current Gaussian set, preserves direction, and compresses outliers without a hard feature clamp. Concatenating the 9-D state encoding with transformed signals for the gradient, first moment, and root second moment gives
\begin{equation}
\mathbf{f}_i^{(t)}=[\mathbf{e}(\mathbf{g}_i^{(t)}),\phi(\mathbf{d}_i^{(t)}),
\phi(\mathbf{m}_i^{(t+1)}),\phi(\sqrt{\mathbf{v}_i^{(t+1)}+\epsilon})]\in\mathbb{R}^{33}.
\label{eq:local_features}
\end{equation}

\subsection{Learned Transition for a Fixed Horizon}
\label{sec:fixed_optimizer}
A fully independent primitive update cannot distinguish an exceptional local gradient from a mismatch across the representation, whereas full self-attention over tens of thousands of primitives is quadratic in $N$. The reference model for a fixed horizon therefore uses the mean set descriptor
\begin{equation}
\overline{\mathbf{f}}=\frac{1}{N}\sum_{i=1}^{N}\mathbf{f}_i
\label{eq:global_pool}
\end{equation}
and processes $[\mathbf{f}_i,\overline{\mathbf{f}}]\in\mathbb{R}^{66}$ with one shared MLP. Each hidden block is Linear--LayerNorm--SiLU. An output layer initialized to zero produces logits $\mathbf{o}_i$ and a smooth limiter with two stages,
\begin{equation}
\mathbf{z}_i=\ell\tanh(\mathbf{o}_i/\ell),\qquad
\mathbf{u}_i=\tanh(\mathbf{z}_i),\qquad \ell=2,
\label{eq:compact_action}
\end{equation}
so the initial learned optimizer is an identity transition.

\begin{figure*}[!t]
    \centering
    \includegraphics[width=\textwidth]{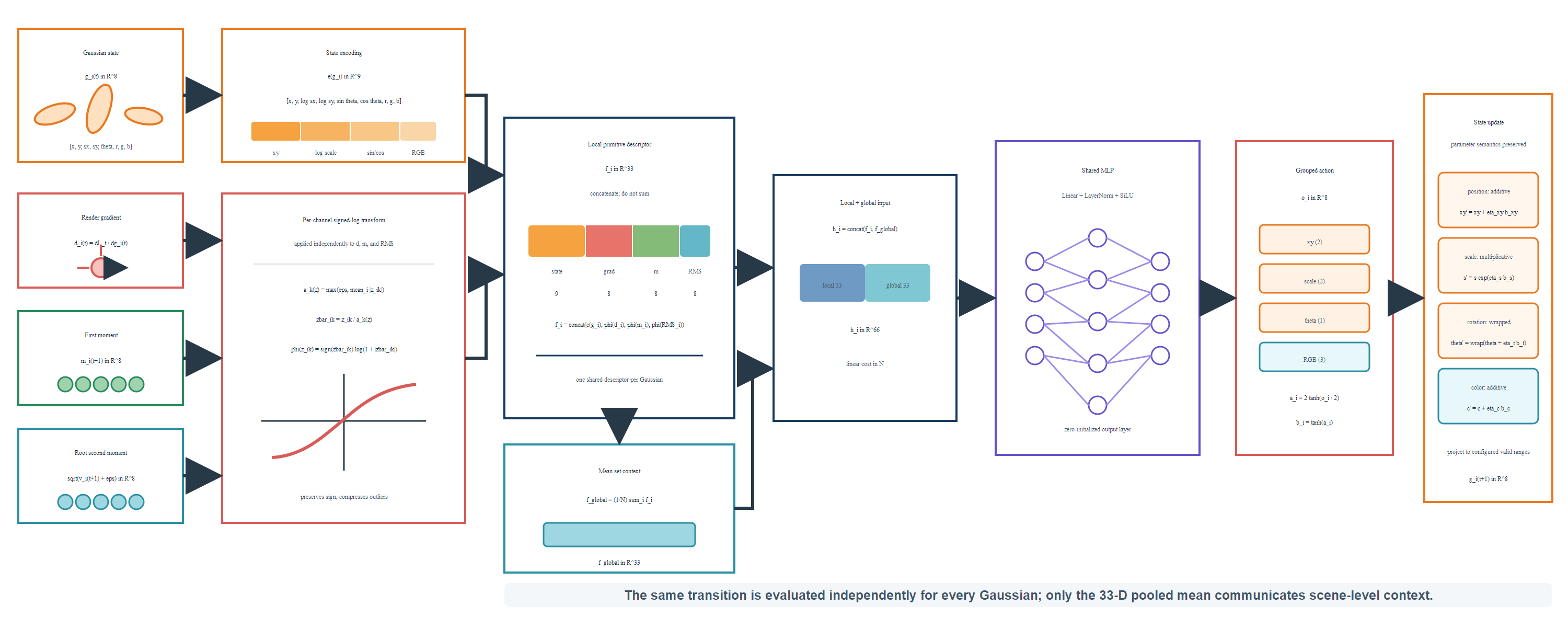}
    \caption{Learned transition for a fixed horizon. A 9-D state encoding, including periodic sine/cosine rotation channels, and three normalized 8-D optimization signals form a 33-D primitive descriptor. Mean set pooling supplies an additional 33-D context vector. The same MLP maps the resulting 66-D input to grouped updates of the Gaussian state with eight dimensions. \methodext{} retains this state path and augments it with the residual, spatial, progress, and control signals described in Sec.~\ref{sec:anytime_optimizer}.}
    \label{fig:optimizer}
\end{figure*}

The four parameter groups use update geometries matched to their semantics:
\begin{align}
\Delta\boldsymbol{\mu}_i&=\alpha_{xy}\mathbf{u}_{i,xy},\\
\Delta\mathbf{s}_i&=\mathbf{s}_i\odot
\left[\exp(\alpha_s\mathbf{u}_{i,s})-\mathbf{1}\right],\\
\Delta\theta_i&=\alpha_{\theta}u_{i,\theta},\\
\Delta\mathbf{c}_i&=\alpha_c\mathbf{u}_{i,c}.
\label{eq:group_updates}
\end{align}
Position, rotation, and color are updated additively; scale is updated multiplicatively so that a comparable action induces proportional expansion or contraction. We use $(\alpha_{xy},\alpha_s,\alpha_\theta,\alpha_c)=(0.02,0.25,0.08,0.25)$. The persistent state is projected to $[-0.05,1.05]$ for position, $[10^{-5},0.5]$ for scale, and $[-3,3]$ for RGB, while rotation is wrapped periodically. The renderer receives this projected state directly; its RGB output uses a straight through clamp to $[0,1]$ before loss evaluation. Figure~\ref{fig:optimizer} summarizes the state and feature flow for the fixed horizon.

\subsection{Extended Transition Across Multiple Horizons}
\label{sec:anytime_optimizer}
The model with a fixed horizon is optimized for short trajectories. A transition expected to remain useful from one to tens of rollouts additionally requires information about residual structure, spatial coordination, and optimization progress. \methodext{} retains $O(N)$ primitive processing but replaces the single action head with a contextual, preconditioned transition.

For each Gaussian, a 35-D residual descriptor samples a 19-channel image map at its center. These channels are signed RGB residual (3), mean absolute residual (1), grayscale residual (1), target RGB (3), rendered RGB (3), target and residual Sobel derivatives and magnitudes (6), local target variance (1), and pooled residual magnitude (1). At the four points $\boldsymbol\mu_i\pm s_{x,i}\mathbf R(\theta_i)\mathbf e_x$ and $\boldsymbol\mu_i\pm s_{y,i}\mathbf R(\theta_i)\mathbf e_y$, we additionally sample mean absolute residual, grayscale residual, target edge magnitude, and residual edge magnitude, adding 16 values. A linear layer projects the resulting 35-D descriptor to 32 dimensions. Mean and root mean square pooling of the 33-D primitive features are jointly projected to a second 32-D context. For spatial communication aligned with the image, primitive features are averaged by scatter onto a $32\times32$ grid, processed by two $3\times3$ convolutional blocks, and bilinearly sampled back at the primitive centers, yielding another 32-D signal in $O(N+32^2)$ time. Six scalars encode the transformed absolute rollout index, its inverse square root, log loss, relative loss trend, gradient RMS, and the ratio of moment RMS to gradient RMS; Linear--LayerNorm--SiLU projects them to 16 dimensions. The resulting 145-D descriptor is processed by a shared trunk with six layers of width 512.

The extended model starts from a clipped preconditioned direction based on Adam,
\begin{equation}
\mathbf{p}_i^{(t)}=\operatorname{clip}\!\left(
-\frac{\mathbf{m}_i^{(t+1)}}{\sqrt{\mathbf{v}_i^{(t+1)}+\epsilon}},-3,3\right)
\label{eq:preconditioned_direction}
\end{equation}
and predicts, independently for position, scale, rotation, and color, a gain $\mathbf{a}$, residual $\mathbf{r}$, and sigmoid gate $\mathbf{q}$:
\begin{equation}
\begin{aligned}
\widetilde{\mathbf{u}}_{i,k}&=\mathbf{q}_{i,k}\odot
\left(2\sigma(\mathbf{a}_{i,k})\odot\mathbf{p}_{i,k}
+0.25\tanh(\mathbf{r}_{i,k})\right),\\
&\hspace{18mm} k\in\{xy,s,\theta,c\}.
\end{aligned}
\label{eq:gated_preconditioner}
\end{equation}
An elementwise smooth limiter, $\mathbf{u}_{i,k}=3\tanh(\widetilde{\mathbf{u}}_{i,k}/3)$, bounds the action of each group head before global control. A global controller pools trunk activations by mean and RMS, predicts one multiplicative gain per parameter group in $[0,1.5]$, and outputs a stop probability used as an auxiliary training signal; the controlled action can therefore reach 4.5 in magnitude. The reported experiments with fixed cardinality execute the complete requested horizon, keeping compute and measured latency deterministic.

After conversion to geometric updates by Eq.~\eqref{eq:group_updates}, a safeguard based on first order information projects any ascent direction onto the descent half-space. Let $\mathbf{d}^{(t)}=\operatorname{vec}(\{\mathbf{d}_i^{(t)}\}_{i=1}^{N})$ denote the concatenated reconstruction gradient and let $\Delta\mathcal{G}^{(t)}$ denote the concatenated proposed update. If $\langle\Delta\mathcal{G}^{(t)},\mathbf{d}^{(t)}\rangle>0$, we apply
\begin{equation}
\Delta\mathcal{G}^{(t)}\leftarrow\Delta\mathcal{G}^{(t)}-
\frac{\langle\Delta\mathcal{G}^{(t)},\mathbf{d}^{(t)}\rangle}
{\|\mathbf{d}^{(t)}\|_2^2+\epsilon}\mathbf{d}^{(t)}.
\label{eq:descent_projection}
\end{equation}
This projection enforces a nonpositive directional derivative of first order; it does not guarantee a lower nonlinear loss after the update.

\subsection{Meta Training and Output Policy During Inference}
The learned optimizer is trained end to end over unrolled fitting trajectories. At rollout $t$, the current state is rendered, a reconstruction gradient is computed with respect to the Gaussian parameters, the moment state is updated, and the learned transition is applied. The gradient over Gaussian parameters is detached before it enters the optimizer network, avoiding differentiation of second order through the rasterizer.

The outer AdamW update is applied after each chunk of truncated backpropagation rather than only after a complete trajectory. For a chunk $\mathcal{C}_j$ of length $K_j$, the objective for the fixed horizon is
\begin{equation}
\mathcal{L}_{\mathcal{C}_j}=
\frac{\sum_{k=1}^{K_j}\gamma^{K_j-k}
\mathcal{L}_{\mathrm{vis}}^{(t_j+k)}}
{\sum_{k=1}^{K_j}\gamma^{K_j-k}},
\label{eq:chunk_objective}
\end{equation}
after which the Gaussian state and both moment tensors are detached before the next chunk. The hard state projection in Sec.~\ref{sec:fixed_optimizer} enforces the persistent parameter ranges after every update.

For \methodext{}, Eq.~\eqref{eq:chunk_objective} is augmented by (i) a hinge on relative MSE increase, (ii) binary supervision of the stop head using a threshold of $10^{-4}$ on relative improvement, and (iii) normalized update energy when a proposed update fails to improve MSE. A fixed point term at each chunk boundary drives the predicted action toward zero under zero gradient and moment inputs and drives the stop probability toward one. The respective weights are $1.0$, $0.05$, $0.01$, and $0.02$. Its visual training objective is $0.8\mathcal{L}_1+0.2(1-\mathrm{SSIM})$ with an additional Sobel reconstruction term weighted by 0.05. The optimizer input gradient is computed from L1 with probability 0.25 and from the complete visual objective otherwise.

The two compact checkpoints target fixed operating points. The model with two rollouts contains three hidden layers of width 256 and is trained for two rollouts with TBPTT length two. The compact model oriented toward quality contains three hidden layers of width 512 and is trained for eight rollouts with TBPTT length eight. Both are trained for 20 epochs at $512\times512$ with 30k Gaussians, batch size 12, AdamW learning rate $10^{-4}$, weight decay $10^{-4}$, gradient clipping at one, and $\gamma=0.9$. Both use the CLIC Professional training corpus and select a checkpoint after each epoch at the intended rollout horizon. Kodak, CLIC Professional test, and all images in the Image-GS evaluation collection are excluded from optimizer training and checkpoint selection.

\methodext{} is trained independently rather than obtained by extending a compact checkpoint. It uses the architecture in Sec.~\ref{sec:anytime_optimizer}, trajectories of up to 100 rollouts, TBPTT length five, $\gamma=0.95$, batch size two, learning rate $5\times10^{-5}$, and weight decay $10^{-4}$. Training uses 200 DIV2K training images, while checkpoint selection uses the disjoint official DIV2K validation split \cite{agustsson2017div2k}. The horizon sampler exposes the model to both short prefixes and long trajectories up to 100 rollouts. Resolution, Gaussian budget, initial scale, and ratio of uniform initialization are jittered by 10\%, 15\%, 10\%, and 0.05, respectively. The retained checkpoint maximizes validation PSNR averaged over the predefined prefixes $\{1,2,4,8,16,32,64,100\}$. All network weights are frozen before test evaluation.

For a capped \methodext{} run, the output is the incumbent: the Gaussian state with the lowest target MSE observed within the requested trajectory. Incumbent selection is part of the optimizer output policy. The fitted target and its reconstruction objective are available by definition, so selection uses neither annotations nor aggregate information from the test set. Every requested rollout is still executed, and the reported runtime includes the complete trajectory and final render. Consequently, selection changes only which evaluated state is returned, not the compute budget. Experiments at exact rollout prefixes report the raw state at the specified rollout and bypass this policy, exposing the underlying trajectory directly. In Algorithm~\ref{alg:inference}, $\mathbf C^{(t)}$ is empty for the compact transition and contains residual, spatial, progress, and control context for \methodext{}; $\mathcal L_{\mathrm{grad}}$ is either the full autograd objective or the L1 objective used for low latency in Sec.~\ref{sec:direct_gradient}.

\begin{algorithm}[!t]
\caption{Fitting an individual target and returning the incumbent}
\label{alg:inference}
\begin{algorithmic}[1]
\REQUIRE Target image $\mathbf I$, rollout budget $T$, Gaussian budget $N$, frozen optimizer $F_{\psi}$
\STATE $\mathcal G^{(0)}\leftarrow\operatorname{Initialize}(\mathbf I,N)$; $\mathbf m^{(0)},\mathbf v^{(0)}\leftarrow\mathbf 0$
\STATE $\mathcal G_{\star}\leftarrow\mathcal G^{(0)}$; $\ell_{\star}\leftarrow\operatorname{MSE}(\mathcal R(\mathcal G^{(0)}),\mathbf I)$
\FOR{$t=0,\ldots,T-1$}
    \STATE $\widehat{\mathbf I}^{(t)}\leftarrow\mathcal R(\mathcal G^{(t)})$
    \STATE $\mathbf d^{(t)}\leftarrow\partial\mathcal L_{\mathrm{grad}}/\partial\mathcal G^{(t)}$
    \STATE Update $\mathbf m^{(t+1)},\mathbf v^{(t+1)}$ using Eq.~\eqref{eq:moments}
    \STATE $\Delta\mathcal G^{(t)}\leftarrow F_{\psi}(\mathcal G^{(t)},\mathbf d^{(t)},\mathbf m^{(t+1)},\mathbf v^{(t+1)},\mathbf C^{(t)})$
    \STATE Apply grouped update and state constraints; apply Eq.~\eqref{eq:descent_projection} for \methodext{}
    \STATE $\mathcal G^{(t+1)}\leftarrow\mathcal G^{(t)}+\Delta\mathcal G^{(t)}$
    \STATE $\ell^{(t+1)}\leftarrow\operatorname{MSE}(\mathcal R(\mathcal G^{(t+1)}),\mathbf I)$
    \IF{$\ell^{(t+1)}<\ell_{\star}$}
        \STATE $\mathcal G_{\star}\leftarrow\mathcal G^{(t+1)}$; $\ell_{\star}\leftarrow\ell^{(t+1)}$
    \ENDIF
\ENDFOR
\RETURN $\mathcal G^{(T)}$ for the exact rollout prefix, or incumbent $\mathcal G_{\star}$ for a capped result
\end{algorithmic}
\end{algorithm}

\subsection{Direct Cached Gradient Path}
\label{sec:direct_gradient}
We decouple the visual objective used for meta training from the update signal used by the deployment point with the lowest latency. Full autograd differentiates the complete L1--SSIM objective through the renderer. The fused L1 backend instead invokes the same Image-GS CUDA projection and rasterization kernels directly in the forward and backward passes. For a clamped reconstruction $\widehat{\mathbf I}$, it forms the following vector in image space:
\begin{equation}
\mathbf v_{\mathrm{L1}}=
\frac{\lambda_1}{3HW}\operatorname{sign}(\widehat{\mathbf I}-\mathbf I)
\label{eq:direct_l1_vjp}
\end{equation}
This vector is injected into the renderer backward pass to obtain the corresponding L1 vector--Jacobian product with respect to the eight Gaussian parameters. The cached implementation reuses resolved CUDA helper handles and the target tensor after permutation; projection, binning, sorting, and rasterization intermediates are recomputed at every rollout. The learned transition and Gaussian state constraints are identical across backends. Full L1--SSIM autograd remains a supported operating point oriented toward quality, while the fused L1 path is the measured real-time operating point. Table~\ref{tab:gradient_backend} reports their explicit tradeoff between latency and quality.

The shared MLP, pooling, and updates applied to each primitive are $O(N)$. The complete rollout additionally includes rasterizer forward and backward passes, whose cost depends on projected support and tile overlap. Equation~\eqref{eq:auto_scale} controls the initial projected support when resolution and Gaussian budget change jointly.

\section{Experimental Protocol}
\label{sec:protocol}

\subsection{Datasets, Splits, and Metrics}
We evaluate three complementary protocols. The \emph{Image-GS collection} is the complete set of 44 images distributed with the official Image-GS implementation \cite{zhang2025imagegs,imagegsdataset}. Each image is cropped around its center without geometric distortion and resized to $512\times512$; methods with controlled cardinality use 50k Gaussians. This protocol compares the natural operating point at eight rollouts and a \methodext{} cap of 50 rollouts against available one second settings with fixed cardinality and adaptive predictors in their native configurations. The capped run executes all 50 updates and returns the objective incumbent defined by Algorithm~\ref{alg:inference}; its method time includes the complete trajectory and final render. Kodak contains 24 images \cite{kodakdataset}, and the held out CLIC Professional test set contains 250 images \cite{clicdataset}. Both are evaluated at native resolution with 30k Gaussians where supported. Methods with adaptive cardinality report their measured mean primitive count and are separated from rows with controlled cardinality.

All reported test images are disjoint from the images used to train or select an optimizer checkpoint. No Kodak, CLIC Professional test, or Image-GS evaluation image is used to train the optimizer, select a checkpoint, tune a hyperparameter, or choose a reported rollout cap. Evaluation manifests and preprocessing parameters are included in the released artifact.

We recompute PSNR, SSIM, MS-SSIM, and LPIPS with an AlexNet backbone (LPIPS-A) \cite{wang2004ssim,zhang2018lpips} from saved RGB reconstructions using one metric implementation. Method time excludes process launch, environment activation, disk I/O, and metric computation. All CUDA timings are synchronized. The controlled latency study uses all 24 Kodak images resized to $512\times512$, ten runs for warmup, and twenty timed repetitions per image. Paired 95\% confidence intervals use 2000 bootstrap resamples over images with seed 1234.

\subsection{Baselines, Timing, and Reproducibility}
We compare against GaussianImage \cite{zhang2024gaussianimage}, Image-GS \cite{zhang2025imagegs}, GaussianImage++ \cite{li2026gaussianimagepp}, Instant-GI \cite{zeng2025instant}, Fast-2DGS \cite{wang2026fast2dgs}, and AIR \cite{zeng2026air}. Each method runs in its own released environment through a common controller. We preserve the native initialization and adaptive cardinality of every method, record the actual primitive count, and recompute all quality metrics centrally. Unsupported settings are omitted rather than imputed. Methods with controlled and adaptive cardinality are separated in the principal tables because Gaussian count determines representation capacity but is not treated as a bitrate.

For \method, timing across methods begins at seeded initialization and ends after the final render; it therefore includes all learned rollouts and bookkeeping for the incumbent. Other repositories retain their released timed region for fitting or inference. In particular, the available Fast-2DGS worker reports its fine-tuning segment of one second and final render but excludes preprocessing by its prior network, making the reported comparison conservative with respect to its complete pipeline. Instrumentation at release level is consequently not identical across methods. The matched attribution and latency decomposition studies use a separate synchronized harness within \method{} and provide the strict causal and frame scale timing evidence; these measurements are not numerically interchangeable with the table spanning different repositories.

All measurements were obtained on one NVIDIA RTX~4090 under Windows, Python~3.10.19, PyTorch~2.4.0, and CUDA~11.8. Checkpoints were frozen before test evaluation. The artifact records checkpoint hashes, environment manifests, seeds, metrics for each image, saved reconstructions, split manifests, and timing files for each stage. We evaluate representation fitting fidelity and latency, not rate--distortion coding. Source code, trained checkpoints, and evaluation artifacts will be released.

\section{Results}
\label{sec:results}

\subsection{Fitting at Frame Scale and Latency}
\label{sec:latency_results}
\begin{figure}[!t]
\centering
\includegraphics[width=\columnwidth]{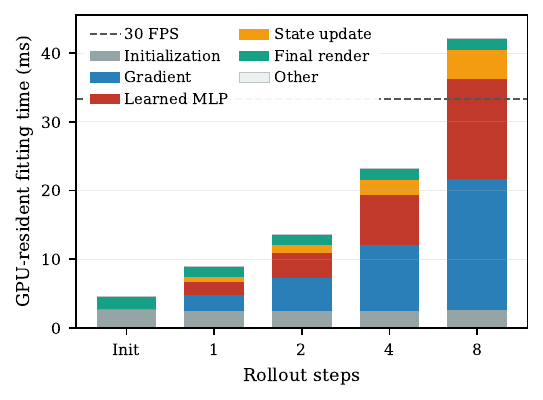}
\caption{Decomposition of fitting time on the GPU for the same runs as Table~\ref{tab:timing_breakdown}. The dashed line marks a 30-FPS frame interval.}
\label{fig:latency_breakdown}
\end{figure}

Table~\ref{tab:timing_breakdown} decomposes the complete path designed for low latency, and Fig.~\ref{fig:latency_breakdown} visualizes its component costs on the GPU. With two rollouts, fitting plus the final render requires 13.318~ms when the target resides on the GPU and 13.943~ms end to end, corresponding to 71.72~FPS. Four rollouts remain below the 33.33~ms interval of a 30-FPS stream at 23.292~ms, whereas eight rollouts require 41.623~ms. Runtime grows approximately linearly with rollout count. Gradient computation and the learned MLP dominate the variable cost; initialization and final rendering remain nearly constant.

\begin{table*}[!t]
\caption{Synchronized latency decomposition on an RTX~4090 over 24 Kodak images at $512\times512$, 30k Gaussians, batch size one, and the direct cached L1 backend. Means use 10 warm-ups and 20 repetitions per image. End-to-end time includes transfers and the final render. Stage columns are measured separately and need not sum exactly to the independently timed totals.\label{tab:timing_breakdown}}
\centering
\scriptsize
\setlength{\tabcolsep}{3.4pt}
\begin{tabular}{lrrrrrrrrr}
\toprule
Rollouts & Init. & Gradient & MLP & Update & Render & Fit total & End-to-end & FPS $\uparrow$ & PSNR\\
 & \multicolumn{7}{c}{Time (ms)} & & (dB)\\
\midrule
0 & 2.701 & 0 & 0 & 0 & 1.923 & 4.175 & 4.815 & 207.68 & 22.742\\
1 & 2.419 & 2.422 & 1.874 & 0.611 & 1.638 & 8.787 & 9.406 & 106.31 & 27.623\\
2 & 2.431 & 4.776 & 3.692 & 1.116 & 1.631 & 13.318 & 13.943 & 71.72 & 29.270\\
4 & 2.451 & 9.547 & 7.368 & 2.151 & 1.650 & 22.639 & 23.292 & 42.93 & 30.265\\
8 & 2.517 & 19.143 & 14.641 & 4.220 & 1.676 & 40.945 & 41.623 & 24.03 & 30.491\\
\bottomrule
\end{tabular}
\end{table*}

Table~\ref{tab:gradient_backend} isolates the choices of update signal and execution backend. Direct cached L1 reduces time per rollout by 41.5\% relative to full L1--SSIM autograd, while full autograd adds 0.315~dB and 0.0192 SSIM after two updates. Caching accelerates the same direct L1 signal by 21.0\% without changing reconstruction quality. The implementation therefore exposes two reproducible operating points: fused L1 feedback for minimum latency and autograd over the full objective when the additional quality justifies its cost.

\begin{table}[!t]
\caption{Gradient backend at $512\times512$, 30k Gaussians, and two rollouts.\label{tab:gradient_backend}}
\centering
\footnotesize
\setlength{\tabcolsep}{4pt}
\begin{tabular}{lccc}
\toprule
Backend & PSNR & SSIM & Time/rollout (ms)\\
\midrule
Autograd (L1+SSIM) & \textbf{29.585} & \textbf{0.8541} & 8.623\\
Direct L1 & 29.270 & 0.8349 & 6.382\\
Direct L1 cached & 29.270 & 0.8349 & \textbf{5.045}\\
\bottomrule
\end{tabular}
\end{table}

\subsection{Controlled Comparison of Quality and Latency}
\label{sec:controlled_results}
\begin{figure*}[!t]
\centering
\includegraphics[width=\textwidth]{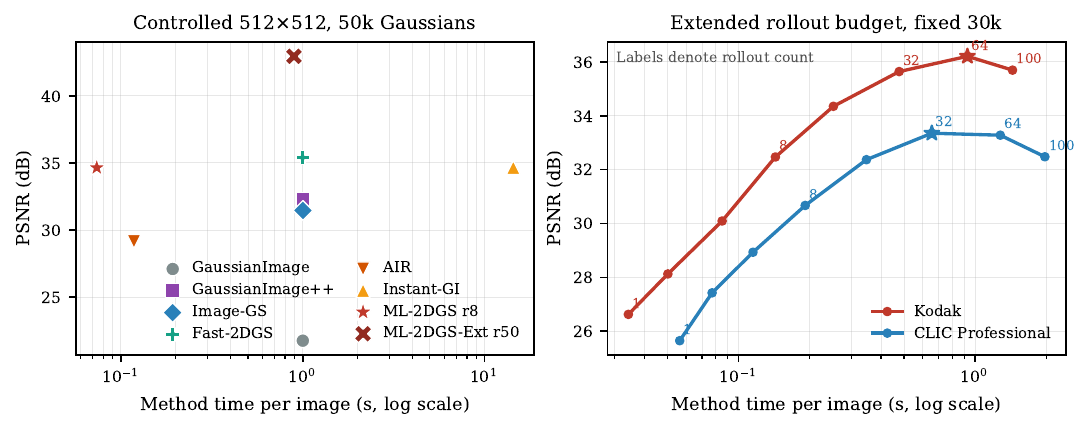}
\caption{Measured relation between quality and latency. Left: the controlled Image-GS comparison. The point with eight rollouts provides fitting with low latency, while the capped trajectory of 50 rollouts with incumbent output exceeds all evaluated one second baselines in 0.895~s. Right: raw \methodext{} quality at exact rollout prefixes improves through a broad useful range before peaking at 64 rollouts on Kodak and 32 on CLIC.}
\label{fig:quality_latency}
\end{figure*}

Table~\ref{tab:imagegs_reconstruction} provides the primary comparison of quality and latency across methods, and Fig.~\ref{fig:quality_latency} places the measured operating points on a common plane of quality versus time. The operating point with eight rollouts reaches 34.639~dB, 0.9585 SSIM, and 0.0206 LPIPS-A in 73.7~ms. Instant-GI obtains nearly identical mean PSNR and SSIM, but its measured adaptive fitting path requires 14.37~s per image. When a subsecond rather than frame scale budget is available, the \methodext{} trajectory with 50 rollouts and incumbent output reaches 42.932~dB, 0.9864 SSIM, and 0.0034 LPIPS-A in 0.895~s. The complete computation of 50 rollouts is included in this time. Relative to Fast-2DGS, the strongest baseline with controlled cardinality in this protocol, this operating point improves PSNR by 7.536~dB; its complete trajectory of 0.895~s is also shorter than the reported 1.001~s Fast-2DGS fine-tuning segment, which excludes preprocessing by its prior network. The compact and extended rows therefore represent two deliberately different operating regimes of the same principle for learned gradient updates.

\begin{table*}[!t]
\caption{Comparison of quality and latency on the complete Image-GS collection of 44 images at $512\times512$. Rows with controlled cardinality use 50k Gaussians. Baselines use their released timed region; for Fast-2DGS this is its fine-tuning segment of one second and final render, excluding preprocessing by its prior network. The \methodext{} row with 50 rollouts reports its complete trajectory and returns the objective incumbent. Methods with adaptive cardinality report their measured mean Gaussian count and are separated below the midrule. Best quality and latency within each group are bold.\label{tab:imagegs_reconstruction}}
\centering
\footnotesize
\setlength{\tabcolsep}{5pt}
\begin{tabular}{llrrrrrr}
\toprule
Method & Procedure during inference & Gaussians & PSNR $\uparrow$ & SSIM $\uparrow$ & LPIPS-A $\downarrow$ & Time (s) $\downarrow$ & Images\\
\midrule
GaussianImage (Cholesky) & 1-s fitting & 50,000 & 21.763 & 0.5331 & 0.4132 & 1.0010 & 44\\
GaussianImage (RS) & 1-s fitting & 50,000 & 20.515 & 0.4976 & 0.5029 & 1.0013 & 44\\
Image-GS & 1-s fitting & 50,000 & 31.456 & 0.9341 & 0.0547 & 1.0026 & 44\\
GaussianImage++ & 1-s fitting & 50,000 & 32.257 & 0.8947 & 0.0969 & 1.0012 & 44\\
Fast-2DGS & 1-s fine-tuning & 50,000 & 35.396 & 0.9623 & 0.0250 & 1.0014 & 44\\
\method{} (ours) & 8 learned rollouts & 50,000 & 34.639 & 0.9585 & 0.0206 & \textbf{0.0737} & 44\\
\methodext{} (ours) & 50 rollouts, incumbent output & 50,000 & \textbf{42.932} & \textbf{0.9864} & \textbf{0.0034} & 0.8951 & 44\\
\midrule
AIR & feed-forward & 17,249 & 29.148 & 0.9020 & 0.0554 & \textbf{0.1181} & 44\\
Instant-GI & adaptive fitting & 29,050 & \textbf{34.660} & \textbf{0.9593} & \textbf{0.0210} & 14.3726 & 44\\
\bottomrule
\end{tabular}
\end{table*}

The paired analysis in Table~\ref{tab:paired_statistics} focuses on the operating point with eight rollouts. Against Instant-GI, the mean PSNR difference is $-0.021$~dB and the confidence interval includes zero, while \method{} is $200.10\times$ faster in paired geometric mean. Fast-2DGS retains a statistically supported advantage of 0.758~dB, whereas the model with eight rollouts is $14.68\times$ faster relative to its reported fine-tuning segment. Relative to Image-GS and GaussianImage++, \method{} improves mean PSNR by 3.183 and 2.382~dB, respectively. These speed ratios use synchronized paired timing files associated with this analysis; the 73.7~ms value in Table~\ref{tab:imagegs_reconstruction} is the complete \method{} measurement from the controller across environments.

\begin{table}[!t]
\caption{Paired comparison on the Image-GS collection for the \method{} operating point with eight rollouts. $\Delta$PSNR is \method{} minus the baseline; intervals are paired 95\% CIs from an image bootstrap over 44 images. Win rate is the fraction of images with positive $\Delta$PSNR. Speedups use synchronized paired timed regions rather than the controller time across environments in Table~\ref{tab:imagegs_reconstruction}.\label{tab:paired_statistics}}
\centering
\scriptsize
\setlength{\tabcolsep}{3.2pt}
\begin{tabular}{lccc}
\toprule
Baseline & $\Delta$PSNR [95\% CI] & Win rate & Speedup\\
\midrule
Fast-2DGS & $-0.758$ [$-1.215,-0.337$] & 38.6\% & $14.68\times$\\
Instant-GI & $-0.021$ [$-0.395,0.341$] & 52.3\% & $200.10\times$\\
Image-GS & $+3.183$ [$2.781,3.498$] & 97.7\% & $14.70\times$\\
GaussianImage++ & $+2.382$ [$1.423,3.366$] & 77.3\% & $14.68\times$\\
AIR & $+5.491$ [$5.138,5.828$] & 100\% & $1.73\times$\\
\bottomrule
\end{tabular}
\end{table}

\subsection{Attribution of the Learned Updates}
\label{sec:update_attribution}
The comparison across methods combines different priors, representations, and fitting code. We therefore isolate the learned transition rule with a matched AdamW implementation that shares the seeded initializer, renderer, state with eight parameters, parameter bounds, budget of 50k Gaussians, direct cached L1 gradient, and final metric code. Four learning rates for the parameter groups are selected on 16 disjoint DIV2K validation images by maximizing mean PSNR over one, two, and eight updates, then frozen before evaluating the Image-GS collection of 44 images. The resulting rates for position, scale, rotation, and color are $6.25\times10^{-4}$, $5\times10^{-4}$, $2\times10^{-2}$, and $10^{-2}$, respectively, with $(\beta_1,\beta_2)=(0.9,0.99)$. The control uses zero decoupled weight decay and is therefore equivalent to Adam. Every row in Table~\ref{tab:matched_adam} includes one common final render.

\begin{table*}[!t]
\caption{Matched attribution of the learned update rule on all 44 Image-GS images at $512\times512$ and 50k Gaussians. All rows share initialization, rendering, state constraints, and gradient computation. Times are synchronized means after warmup; bold denotes the better result within each pair of rows.\label{tab:matched_adam}}
\centering
\footnotesize
\setlength{\tabcolsep}{4.5pt}
\begin{tabular}{llrrrrr}
\toprule
Method & Constraint & Gradient evaluations & PSNR $\uparrow$ & SSIM $\uparrow$ & LPIPS-A $\downarrow$ & Time (ms) $\downarrow$\\
\midrule
AdamW & equal updates & 1 & 26.281 & 0.8315 & 0.2267 & \textbf{8.4}\\
\method{} & equal updates & 1 & \textbf{26.954} & \textbf{0.8409} & \textbf{0.2018} & 13.6\\
AdamW & equal updates & 2 & 28.247 & 0.8793 & 0.1191 & \textbf{11.6}\\
\method{} & equal updates & 2 & \textbf{29.480} & \textbf{0.8948} & \textbf{0.0951} & 21.3\\
AdamW & equal updates & 8 & 31.887 & 0.9328 & 0.0461 & \textbf{31.1}\\
\method{} & equal updates & 8 & \textbf{34.645} & \textbf{0.9577} & \textbf{0.0206} & 68.5\\
\midrule
AdamW & calibrated target & 23 & 33.527 & 0.9518 & 0.0286 & 77.7\\
\method{} & natural r8 & 8 & \textbf{34.645} & \textbf{0.9577} & \textbf{0.0206} & \textbf{68.5}\\
\bottomrule
\end{tabular}
\end{table*}

At equal update counts, the learned transition improves mean PSNR over AdamW by 0.673, 1.233, and 2.759~dB after one, two, and eight gradient evaluations, respectively. The paired bootstrap 95\% confidence intervals are $[0.558,0.815]$, $[1.162,1.305]$, and $[2.411,3.030]$~dB, and the learned transition wins on 44/44, 44/44, and 43/44 images. Its MLP increases the cost of an individual update, but the widening quality margin demonstrates that each reconstruction gradient is converted into a substantially more effective state transition. For the control calibrated to latency, 23 AdamW updates are selected on the tuning split against the target budget and then frozen. They require 77.7~ms on the public set, whereas the natural model with eight rollouts requires 68.5~ms and remains 1.119~dB better (95\% CI $[0.708,1.472]$), winning on 40/44 images. AdamW is therefore granted 2.875 times as many gradient evaluations and 1.14 times as much synchronized runtime, yet remains inferior. Because initialization, renderer, gradient backend, state constraints, Gaussian budget, and metric code are shared, this experiment directly attributes the gain to the learned transition.

Table~\ref{tab:component_ablation} tests which conditioning signals affect the transition at a fixed horizon. Each variant is trained independently for 30 epochs on the same 200 DIV2K images with identical capacity, a budget of 30k Gaussians, a rollout curriculum up to eight rollouts, and checkpoint selection based on validation, then evaluated on all 44 public Image-GS images at $512\times512$ with 50k Gaussians and eight rollouts. Disabled feature groups are replaced by zero blocks, preserving the 66-D MLP input, network topology, and parameter count. The experiment therefore attributes conditioning value without conflating it with changes in parameter count or kernels; small timing differences are measurement variation rather than structural speedups. The table uses a separately trained DIV2K reference model under the same protocol, while the headline compact model is the checkpoint trained on CLIC. The comparison of gradient backends is measured separately in Table~\ref{tab:gradient_backend}.

\begin{table}[!t]
\caption{Matched input sensitivity analysis at a fixed horizon on all 44 public Image-GS images. $\Delta$PSNR is relative to the reference configuration; time is the mean fitting time from input to output. Zeroed inputs retain the reference topology and parameter count. All variants use one matched training seed; paired confidence intervals over images are reported in the text.\label{tab:component_ablation}}
\centering
\scriptsize
\setlength{\tabcolsep}{2.5pt}
\begin{tabular}{lrrrr}
\toprule
Variant & PSNR $\uparrow$ & $\Delta$PSNR & SSIM $\uparrow$ & ms $\downarrow$\\
\midrule
Reference configuration & 35.333 & -- & 0.9657 & 94.3\\
No first moment input & \textbf{35.816} & $+0.483$ & 0.9666 & 90.3\\
No RMS history input & 35.130 & $-0.203$ & 0.9646 & 97.4\\
No global pooling & 35.721 & $+0.388$ & 0.9664 & 94.1\\
No signed log transform & 35.370 & $+0.037$ & 0.9630 & 95.5\\
Uniform initialization only & 35.012 & $-0.321$ & \textbf{0.9700} & 91.6\\
\bottomrule
\end{tabular}
\end{table}

The intervention establishes that RMS history is the informative signal from optimizer history at this horizon: suppressing it costs 0.203~dB, with a paired 95\% CI from an image bootstrap of $[0.076,0.329]$ in favor of the reference. Conditioning on the first moment and global mean is not required by this DIV2K model with eight rollouts; suppressing these signals changes PSNR by $+0.483$~dB (CI $[0.233,0.755]$) and $+0.388$~dB (CI $[0.238,0.556]$), respectively. The signed log intervention changes PSNR by only $+0.037$~dB (CI $[-0.080,0.179]$), while initialization from only a uniform distribution changes it by $-0.321$~dB (CI $[-0.646,0.036]$). These results delimit the evidence for each signal instead of assigning all channels equal importance. They also identify a concrete simplification of the compact model to evaluate independently: a transition conditioned on RMS without inputs for the first moment or pooled mean. Because the present interventions retain the original dimensions and use one training seed, they establish conditioning sensitivity, not the parameter count or performance across multiple seeds of that streamlined architecture.

\subsection{Model Footprint}
The learned rule is small relative to the representation fitted for each target. Table~\ref{tab:model_resources} reports trainable parameters, the raw FP32 weight footprint computed from the released checkpoints, and recorded training time.

\begin{table}[!t]
\caption{Resource footprint of the learned optimizer. Training time is the elapsed time stored in the selected checkpoint.\label{tab:model_resources}}
\centering
\scriptsize
\setlength{\tabcolsep}{3.5pt}
\begin{tabular}{lrrr}
\toprule
Model & Parameters & FP32 weights (MB) & Training (h)\\
\midrule
\method{} r2 & 152,328 & 0.61 & 1.09\\
\method{} r8 & 566,792 & 2.27 & 37.04\\
\methodext{} & 1,495,885 & 5.98 & 19.89\\
\bottomrule
\end{tabular}
\end{table}

\subsection{Resolution and Budget Transfer}
Equation~\eqref{eq:auto_scale} allows the checkpoint trained for two rollouts to operate at unseen pairs of resolution and budget without retraining. In Table~\ref{tab:scaling}, Gaussian count grows in proportion to image area, keeping the inferred initial scale in pixels at 1.25. Time from input to output remains below 33.33~ms through $1280\times720$ with 105k Gaussians. At $1920\times1080$, the same checkpoint processes 237k Gaussians in 38.57~ms (25.93~FPS). Reconstruction quality rises because the protocol allocates primitives in proportion to image area; this experiment demonstrates transfer across scale rather than a comparison at fixed capacity or rate--distortion performance.

\begin{table}[!t]
\caption{Transfer without retraining using one checkpoint with two rollouts and a Gaussian count proportional to image area.\label{tab:scaling}}
\centering
\scriptsize
\setlength{\tabcolsep}{3.3pt}
\begin{tabular}{lrrrrr}
\toprule
Resolution & Gaussians & PSNR & SSIM & Time (ms) & FPS\\
\midrule
$256\times256$ & 7,500 & 28.700 & 0.8339 & 12.969 & 77.11\\
$512\times512$ & 30,000 & 29.270 & 0.8349 & 14.145 & 70.70\\
$720\times480$ & 39,551 & 30.641 & 0.8634 & 14.416 & 69.37\\
$1280\times720$ & 105,469 & 32.752 & 0.9019 & 22.554 & 44.34\\
$1920\times1080$ & 237,305 & 33.358 & 0.9142 & 38.566 & 25.93\\
\bottomrule
\end{tabular}
\end{table}

\subsection{Reconstruction at Native Resolution}
Table~\ref{tab:native_quality} places the proposed operating points on a broader spectrum of quality and latency. With eight direct rollouts, \method{} is two to three orders of magnitude faster than the converged iterative baselines with 30k Gaussians, at the expected cost of lower terminal fidelity. \methodext{} narrows this gap after 32 rollouts, requiring 0.48~s on Kodak and 0.66~s on CLIC. AIR and Instant-GI use adaptive Gaussian counts; on CLIC their measured mean budgets are $5.1\times$ and $8.4\times$ the fixed budget of 30k, respectively, and therefore do not provide comparisons at matched capacity.

\begin{table*}[!t]
\caption{Reconstruction at native resolution. ``Gaussians K/C'' reports the mean primitive count on Kodak/CLIC. Fixed methods use 30k on both sets; adaptive methods report measured means. Method time excludes orchestration and metric computation.\label{tab:native_quality}}
\centering
\scriptsize
\setlength{\tabcolsep}{2.6pt}
\begin{tabular}{llrrrrrrrrrr}
\toprule
Method & Procedure during inference & Gaussians K/C & \multicolumn{4}{c}{Kodak (24)} & \multicolumn{4}{c}{CLIC Professional (250)}\\
\cmidrule(lr){4-7}\cmidrule(lr){8-11}
 & & & PSNR & SSIM & LPIPS-A & Time (s) & PSNR & SSIM & LPIPS-A & Time (s)\\
\midrule
GaussianImage & 50k Adam iterations & 30k/30k & 38.408 & 0.9663 & 0.0185 & 115.468 & 33.073 & 0.8779 & 0.2602 & 134.175\\
Image-GS & 10k Adam iterations & 30k/30k & 37.382 & 0.9489 & 0.0673 & 42.120 & \textbf{35.818} & \textbf{0.9053} & \textbf{0.2145} & 75.974\\
GaussianImage++ & 50k Adam iterations & 30k/30k & \textbf{39.415} & \textbf{0.9729} & \textbf{0.0127} & 125.995 & 34.066 & 0.8917 & 0.2301 & 155.091\\
\method{} (ours) & 8 direct rollouts & 30k/30k & 30.428 & 0.8541 & 0.1795 & \textbf{0.070} & 29.713 & 0.8176 & 0.3488 & \textbf{0.095}\\
\methodext{} (ours) & 32 rollouts & 30k/30k & 35.641 & 0.9208 & 0.0889 & 0.477 & 33.353 & 0.8670 & 0.2538 & 0.656\\
\midrule
AIR & feed-forward & 28k/152k & 30.920 & 0.8948 & 0.1113 & \textbf{0.131} & 34.944 & 0.9273 & 0.1195 & \textbf{1.384}\\
Instant-GI & adaptive fitting & 43k/253k & \textbf{39.781} & \textbf{0.9660} & \textbf{0.0483} & 30.151 & \textbf{40.591} & \textbf{0.9613} & \textbf{0.0927} & 39.355\\
\bottomrule
\end{tabular}
\end{table*}

The sweep over exact rollout prefixes in Table~\ref{tab:rollout_sweep} exposes the raw dynamics over long horizons without incumbent selection. Quality improves strongly through 32 rollouts on both datasets and reaches 36.208~dB at 64 rollouts on Kodak. The optimal raw prefix depends on the dataset: CLIC changes by $-0.074$~dB from 32 to 64 rollouts and by $-0.801$~dB at 100, while Kodak changes by $-0.514$~dB from 64 to 100. For a capped service, selecting the incumbent according to the objective converts these evaluated prefixes into a nonincreasing sequence of returned MSE values without reducing or hiding the executed computation. Table~\ref{tab:rollout_sweep} deliberately reports raw iterates so that this output policy remains separable from the learned transition dynamics.

\begin{table}[!t]
\caption{Rollout sweep for the extended model at a fixed 30k budget. Times are seconds per image.\label{tab:rollout_sweep}}
\centering
\scriptsize
\setlength{\tabcolsep}{3.3pt}
\begin{tabular}{rrrrr}
\toprule
Rollouts & Kodak PSNR & Kodak time & CLIC PSNR & CLIC time\\
\midrule
1 & 26.628 & 0.034 & 25.651 & 0.056\\
2 & 28.128 & 0.050 & 27.428 & 0.077\\
4 & 30.094 & 0.085 & 28.936 & 0.115\\
8 & 32.471 & 0.143 & 30.672 & 0.191\\
16 & 34.352 & 0.252 & 32.370 & 0.347\\
32 & 35.641 & 0.477 & \textbf{33.353} & 0.656\\
64 & \textbf{36.208} & 0.927 & 33.279 & 1.276\\
100 & 35.694 & 1.438 & 32.478 & 1.969\\
\bottomrule
\end{tabular}
\end{table}

\subsection{Qualitative Results}
\label{sec:qualitative}
\begin{figure*}[!t]
\centering
\includegraphics[width=\textwidth]{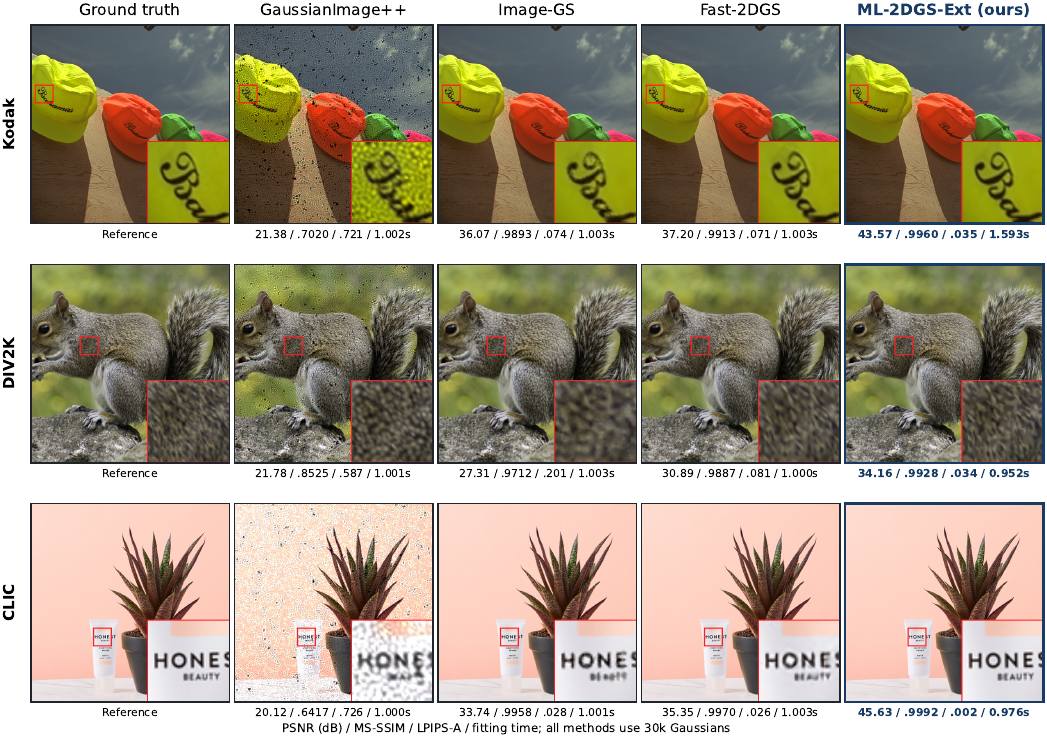}
\caption{Qualitative comparison with controlled cardinality at $512\times512$ and 30k Gaussians. GaussianImage++, Image-GS, and Fast-2DGS use synchronized fitting settings of one second. \methodext{} executes all 50 learned rollouts, returns its objective incumbent, and reports the complete trajectory time. Red boxes identify the same region within each row. Values are PSNR (dB), MS-SSIM, LPIPS-A, and measured fitting time. The DIV2K row is a validation example used only for visualization.}
\label{fig:qualitative_comparison}
\end{figure*}

\begin{figure*}[!t]
\centering
\includegraphics[width=\textwidth]{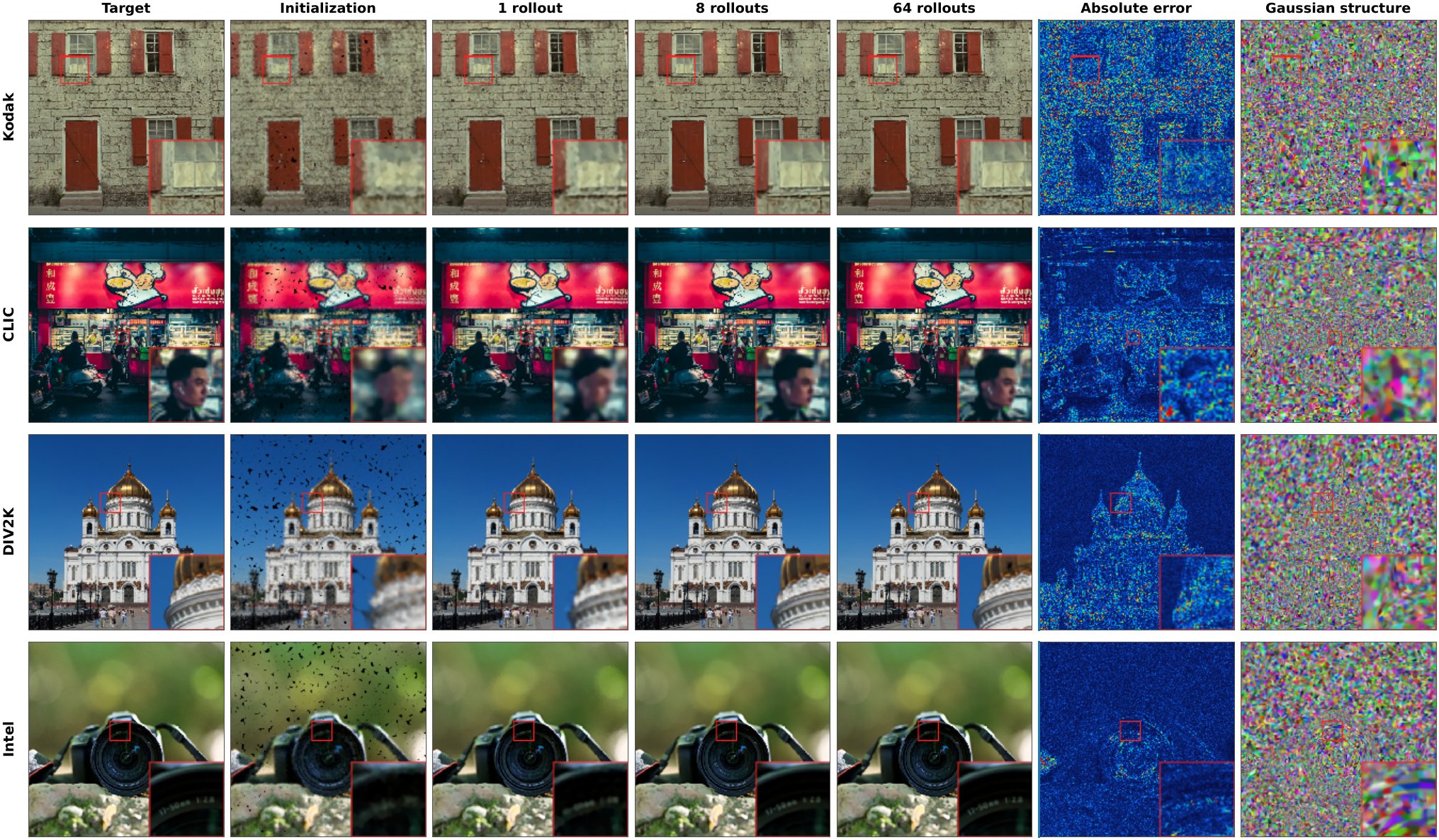}
\caption{Evolution and primitive diagnostics at $512\times512$ with 30k Gaussians on four selected targets. Columns show the target, content-aware initialization, reconstructions after 1, 8, and 64 learned rollouts, the absolute RGB error at rollout 64, and the corresponding explicit Gaussian structure. Pseudocolors in the last column identify individual overlapping primitives and are used only for visualization. All reconstruction columns follow the same trajectory for each target; the DIV2K row is a validation example used only for visualization.}
\label{fig:qualitative_diagnostics}
\end{figure*}

Figure~\ref{fig:qualitative_comparison} compares reconstructions with controlled cardinality on selected Kodak, DIV2K, and CLIC examples. All representations contain 30k Gaussians at $512\times512$. The iterative baselines receive a synchronized fitting budget of one second, while \methodext{} executes a trajectory of 50 rollouts and returns its objective incumbent. On these selected examples with fine detail, \methodext{} obtains the highest PSNR and MS-SSIM and the lowest LPIPS-A in every row. The enlarged regions associate the metric improvement with sharper lettering, fur boundaries, and product label structure rather than only a global pixelwise gain. The DIV2K example belongs to the validation split used for checkpoint selection of the extended model and is included only as a qualitative diagnostic. These examples illustrate attainable behavior but do not substitute for the disjoint results on complete sets in Tables~\ref{tab:imagegs_reconstruction} and~\ref{tab:native_quality}. Figure~\ref{fig:qualitative_diagnostics} exposes the trajectory itself: content-aware seeding establishes the coarse signal, early updates remove dominant residuals, and longer trajectories refine boundaries and texture while preserving an explicit Gaussian state.

\section{Discussion}
\label{sec:discussion}
\method{} amortizes the optimizer rather than the representation of a particular target. This distinction explains both its capability and its computational cost. Unlike a terminal feed-forward predictor, every rollout receives new evidence from the residual of the current reconstruction and can correct the explicit Gaussian state. Unlike a classical optimizer, the transition specialized for each parameter group is learned over an image distribution and converts a small number of gradients into large quality improvements. Each rollout nevertheless requires a differentiable render and backward pass, so the rollout count remains the primary control over quality and latency.

The experiments expose two practically distinct regimes. The compact model with two rollouts converts an unseen $512\times512$ image into a representation of 30k Gaussians and renders the result in 13.94~ms; four rollouts also remain inside a 30-FPS frame interval. This measures fitting, not merely rendering throughput. At eight rollouts, the method approaches the reconstruction quality of recent learned Gaussian pipelines while retaining substantially lower fitting latency. When more time is available, the model trained across several horizons uses the same iterative mechanism of rendering, differentiation, and updating to reach high fidelity within a subsecond budget.

The capped extended result returns the incumbent under target MSE. This is a natural output policy when optimizing an individual target: the objective being fitted is observable at every iterate, and the returned state has the lowest objective among those evaluated within the declared compute cap. The complete trajectory remains included in latency, so the policy neither stops early nor changes the available compute. Raw sweeps over exact rollout prefixes are reported separately and show the transition dynamics before output selection.

The matched attribution experiment is central to interpreting the result. Comparisons across methods necessarily mix initialization, representation design, Gaussian allocation, and implementation. Under a shared initializer, renderer, gradient backend, state constraints, budget, and metric code, the learned transition is 2.76~dB better than AdamW after eight gradients and remains 1.12~dB better when AdamW receives more gradients and more synchronized runtime. This supports the claim that the principal gain arises from how the reconstruction gradient is transformed into geometry and appearance updates.

The conditioning study separates signals that materially support the compact transition with eight rollouts from signals whose benefit is not established at that horizon. RMS history is useful, while the tested channels for the first moment and pooled mean are nonessential for the separately trained DIV2K reference. This finding narrows the design space for a streamlined compact transition; it does not alter the reported behavior of the frozen CLIC checkpoint used in the principal comparison.

The scope of this study is an optimizer with controlled capacity: $N$ is supplied as a service parameter, while initialization and all primitive attributes are adapted to the target. Topology operations that change cardinality, such as densification and pruning, are deliberately outside this formulation; adding them would couple learning the update rule with a second discrete allocation problem and requires a separate controlled study. The implementation supports both full L1--SSIM autograd and a fused L1 feedback path, exposing a measured choice between quality and latency at frame scale rather than conflating the two. The raw trajectory of the variable horizon model has a useful prefix that depends on the dataset; capped operation therefore returns the objective incumbent, while evaluation at exact prefixes remains available. Quantitative measurements use one renderer family and one NVIDIA GPU class, and fitting frames independently does not impose temporal primitive identity. The present work addresses representation fitting fidelity and latency, not compression rate or downstream task accuracy.

The webcam prototype processes frames independently and demonstrates the intended operational setting: a live frame is initialized, converted into an explicit 2D Gaussian state through two learned gradient rollouts, and rendered within the next frame interval. Camera capture and display introduce latency that depends on the system, so the paper bases its quantitative real-time claim on the synchronized measurements of complete fitting in Table~\ref{tab:timing_breakdown}; the live prototype is provided as a supplementary demonstration rather than a separate benchmark.

\section{Conclusion}
We introduced \method, a framework that learns gradient transitions for fitting 2D Gaussian images to individual targets. Rather than directly predicting a terminal representation, the method repeatedly renders its current explicit state, differentiates the reconstruction error, and learns how position, anisotropic scale, rotation, and color should be updated. A checkpoint trained for two rollouts initializes, fits, and renders 30k Gaussians at $512\times512$ in 13.94~ms and 105k Gaussians at $1280\times720$ in 22.55~ms, demonstrating construction at frame scale rather than only rendering at frame scale. A model with eight rollouts reaches 34.64~dB in 73.7~ms on the controlled 50k benchmark. With all other fitting components matched, the learned transition exceeds AdamW by 2.76~dB after eight gradients and by 1.12~dB under a calibrated latency control. A separately trained variable horizon model reaches 42.93~dB in 0.895~s under a fixed cap of 50 rollouts with objective incumbent output. Content-aware capacity allocation, scale transfer that preserves density, fused gradient feedback, and an interface that controls quality and latency through the rollout count together move explicit Gaussian image construction from an offline optimization stage to a real-time primitive for image processing.

\bibliographystyle{IEEEtran}
\bibliography{references}

\begin{IEEEbiography}[{\includegraphics[width=1in,height=1.25in,clip,keepaspectratio]{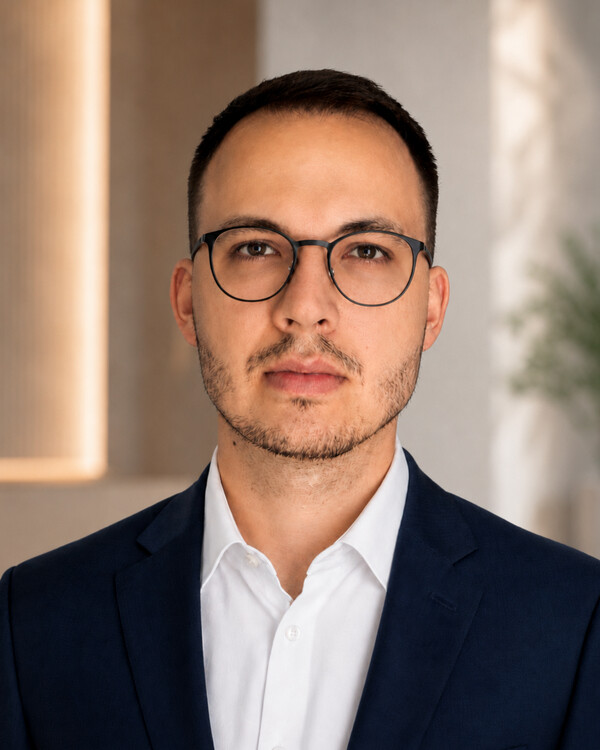}}]{\v{S}imon Tibensk\'y}
received the M.S. degree in telecommunications in 2021 and the Ph.D. degree in telecommunications from the Faculty of Electrical Engineering and Information Technology, Slovak University of Technology in Bratislava, Slovakia.

He is a Research Assistant with the Institute of Multimedia Information and Communication Technologies, Slovak University of Technology in Bratislava. His research interests include Gaussian splatting, 2D and 3D computer vision, photogrammetry, explicit image and scene representations, and real-time reconstruction. His work focuses on improving the quality, efficiency, and robustness of Gaussian representations for static and dynamic visual data.
\end{IEEEbiography}

\begin{IEEEbiography}[{\includegraphics[width=1in,height=1.25in,clip,keepaspectratio]{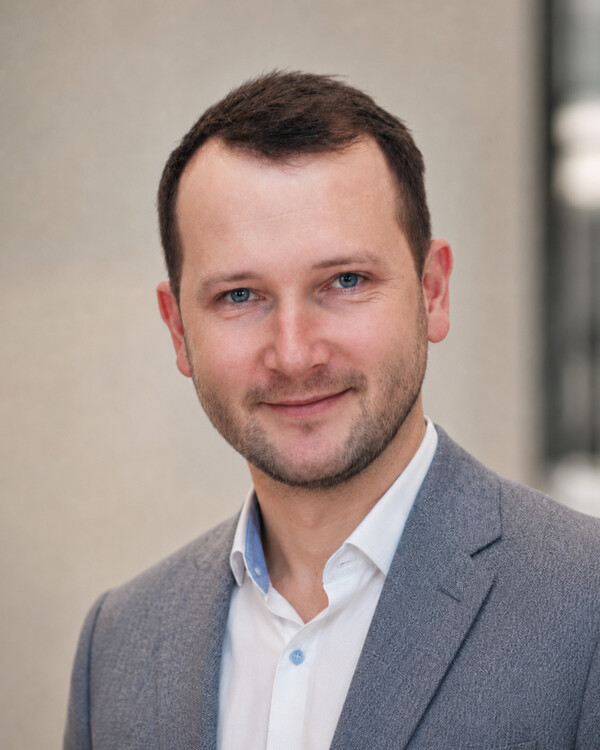}}]{Marek Van\v{c}o}
is a Research Scientist with the Slovak University of Technology in Bratislava. His research interests include machine learning, artificial intelligence, large language models, natural language processing, semantic text analysis, and intelligent information retrieval. His work covers transformer architectures, neural networks, and the development of machine-learning methods for advanced information-processing systems.
\end{IEEEbiography}

\begin{IEEEbiography}[{\includegraphics[width=1in,height=1.25in,clip,keepaspectratio]{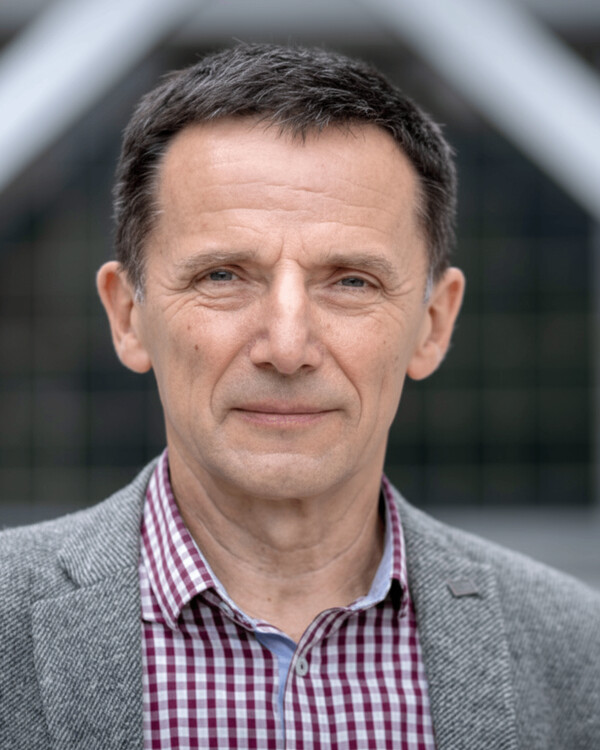}}]{Gregor Rozinaj}
is a Professor with the Slovak University of Technology in Bratislava and the founder of its Multimedia Communications Laboratory. His research spans telecommunications, multimedia systems, artificial intelligence, signal processing, computer vision, telepresence, and 3D imaging. He has authored or coauthored more than 400 scientific publications and has participated in numerous international research collaborations. His work advances multimedia communication and AI-driven visual information systems.
\end{IEEEbiography}

\begin{IEEEbiography}[{\includegraphics[width=1in,height=1.25in,clip,keepaspectratio]{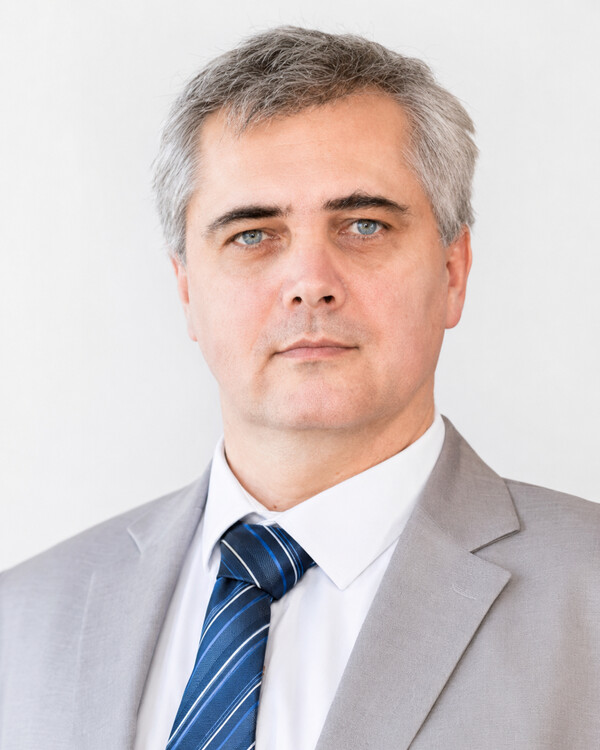}}]{Radoslav Vargic}
is the Director of the Institute of Multimedia Information and Communication Technologies and an Associate Professor with the Slovak University of Technology in Bratislava. His research interests include image and video processing, time--frequency analysis, wavelet transforms and their applications, ICT network architectures, multimedia content adaptation, brain--computer interfaces, and eye tracking. He has authored or coauthored more than 100 scientific publications and several educational materials.
\end{IEEEbiography}

\end{document}